\pdfoutput=1
\documentclass[10pt,twocolumn,letterpaper]{article}

\usepackage[pagenumbers]{cvpr}

\usepackage{cuted} %

\usepackage{currfile} %

\usepackage{caption} %

\usepackage{microtype}

\makeatletter
\renewcommand\paragraph{\@startsection{paragraph}{4}{\z@}{1.2ex \@plus .5ex \@minus .2ex}{-1em}{\normalfont\normalsize\bfseries}}
\makeatother

\usepackage[utf8]{inputenc}
\usepackage[T1]{fontenc}
\usepackage{array}
\usepackage{multirow}

\definecolor{cvprblue}{rgb}{0.21,0.49,0.74}
\usepackage[pagebackref,breaklinks,colorlinks,allcolors=cvprblue]{hyperref}
\hypersetup{pdftitle={Volume Pose Transformer: Ambiguity-Aware Volumetric Correspondence for 6D Pose Estimation},
  pdfauthor={Yufan Zhou, Yushi Lan, Yongwei Chen, Xudong Xu, Minghan Zhu, Xingang Pan}}

\title{Volume Pose Transformer: \\Ambiguity-Aware Volumetric Correspondence for 6D Pose Estimation}

\author{Yufan Zhou$^{1}$ \quad Yushi Lan$^{2}$ \quad Yongwei Chen$^{2}$ \quad Xudong Xu$^{3}$ \quad Minghan Zhu$^{4}$\thanks{Equal advising.} \quad Xingang Pan$^{2}$\footnotemark[1]\\
{\small $^{1}$University of Hong Kong \quad $^{2}$S-Lab, Nanyang Technological University}\\
{\small $^{3}$Shanghai Artificial Intelligence Laboratory \quad $^{4}$University of Michigan}
}
\newlength{\authorextra}
\makeatletter
\patchcmd{\@maketitle}{\vskip .375in}{\vskip\dimexpr.375in-0.4\authorextra\relax}{}{\errmessage{patch1 failed}}
\patchcmd{\@maketitle}{\vspace*{24pt}}{\vspace*{\dimexpr24pt-0.35\authorextra\relax}}{}{\errmessage{patch2 failed}}
\patchcmd{\@maketitle}{\vspace*{12pt}}{\vspace*{\dimexpr12pt-0.25\authorextra\relax}}{}{\errmessage{patch3 failed}}
\makeatother

\begin{document}
\maketitle
\begin{abstract}

Dense correspondence is a natural interface for 6D pose estimation from a known object model, yet most pipelines match pixels between the image and rendered templates, which splits the object's 3D structure across views.
We present Volume Pose Transformer (VPT), which instead defines correspondences on a 3D object volume: for every voxel, including empty and hidden ones, it regresses the pixel where that voxel projects, and a geometric solver recovers the pose.
VPT builds this volume from the latents of a 3D generative model, which encode geometry and appearance together, and fuses them with image features.
When the image does not fully determine the pose, as with symmetric or heavily occluded objects, the correspondences become ambiguous, and a single regressed field collapses to an average of the valid solutions.
VPT therefore predicts several fields, each responsible for solutions near its own reference viewpoint, and selects among them using the visible mask.
On seven BOP datasets, VPT reaches a mean AR of 64.6, compared with 58.4 for Co-op, and on Toys4K under 50\% occlusion it more than doubles the ADD-$0.1d$ accuracy of the best RGB baseline (61 \vs 25).
Project page: \href{https://wiserzhou.github.io/vpt-project-page/}{https://wiserzhou.github.io/vpt-project-page}.

\end{abstract}

\section{Introduction}
\label{sec:introduction}
\begin{figure}[t]
    \centering
\includegraphics[width=\linewidth]{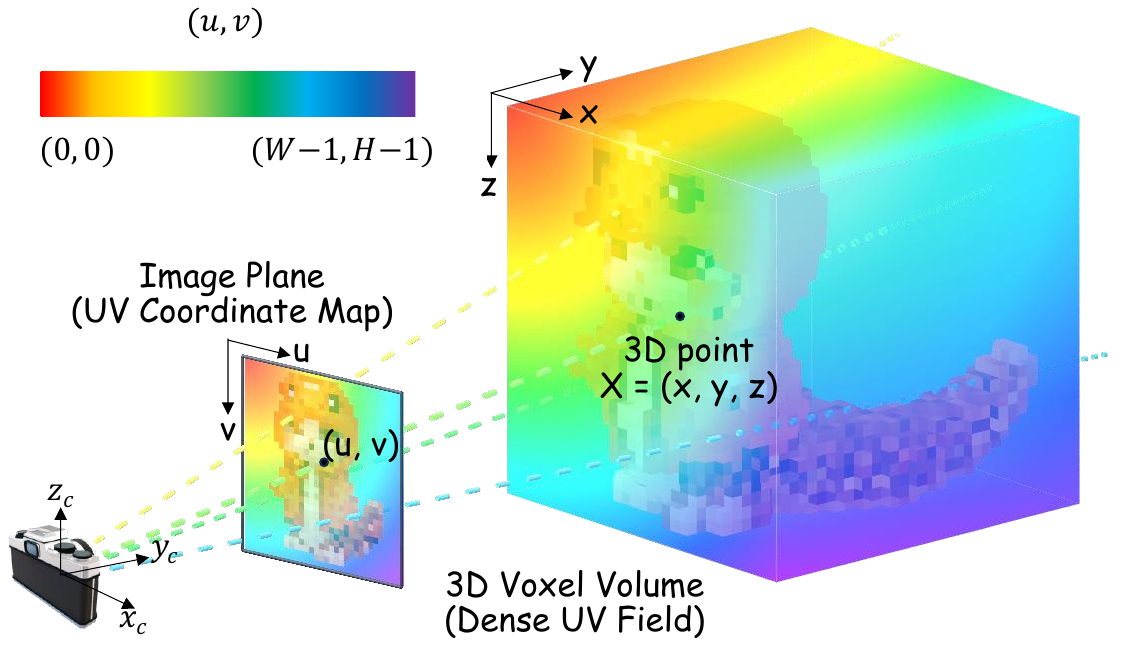}
    \caption{\textbf{Full-cube UV correspondence.} Each voxel $X=(x,y,z)$ in the normalized 3D volume stores its camera-induced image coordinate $(u,v)$, \ie, $(x,y,z)\mapsto(u,v)$, yielding dense 3D--2D constraints for pose recovery.}
    \label{fig:teaser}
\end{figure}

Estimating the 6D pose of an object from a single RGB image, given its 3D model, can be framed as establishing dense correspondences between the image and the object.
This framing grounds pose in camera
geometry and over-parameterizes the estimation, making the solution robust to noise and
partial occlusion
\cite{brachmann2014learning,doumanoglou2016recovering,wang2019nocs,peng2019pvnet,li2019cdpn,park2019pix2pose,zakharov2019dpod,wang2021gdr,haugaard2022surfemb,moon2025co}.
Most existing methods, however, build these correspondences in 2D image space. A typical
pipeline renders the object model into a set of template views, then matches them against the observation
\cite{nguyen2022templates,labbe2022megapose,ornek2024foundpose,nguyen2024gigapose,wen2024foundationpose,moon2025co}.
Under this design, the global 3D structure of the object is fragmented across views, where
each image sees only a 2D visible subset, discarding the rest.

A different path has opened through the 3D generation literature. Recent generative models
represent objects as compact latents, \eg, volumetric grids that jointly encode geometry and
local appearance \cite{xiang2024trellis,xiang2025native}.
This volumetric representation
provides a natural 3D support on which correspondences can be defined globally, without
enumerating rendered templates.

We therefore formulate pose estimation as volumetric correspondence: predicting a dense UV field over a normalized object voxel volume (\cref{fig:teaser}).
For each voxel, the model regresses the pixel coordinates $(u,v)$ at
which that 3D point projects in the current image.
Given the pose, this field is defined entirely by camera projection geometry: it varies smoothly across the volume regardless of object shape or occlusion, and every voxel, occupied or empty, visible or hidden, has a well-defined target.
This gives the pose solver a dense, globally consistent set of 3D--2D constraints, including on parts the image does not show.
CUPID~\cite{huang2025cupid} uses a similar UV-field parameterization jointly with image-to-3D generation; we instead assume a known object model and regress the field directly, focusing on pose estimation itself.

A key difficulty is ambiguity: when the object is symmetric or heavily occluded, several poses explain the image equally well, so the UV field has multiple valid solutions.
Supervising a single regression output with these competing labels makes it collapse toward their average.
We instead predict with multiple heads over a fixed partition of viewpoints: each head only predicts solutions near its own reference viewpoint, so that equivalent solutions no longer compete in supervision. At test time, the head whose pose best agrees with the visible mask is selected.

We instantiate this formulation with \textbf{V}olume \textbf{P}ose \textbf{T}ransformer (\textbf{VPT}), which fuses structured 3D object latents \cite{xiang2024trellis,xiang2025native} and DINOv2~\cite{oquab2024dinov2} image features through a volumetric transformer backbone conditioned on the visible mask and an optional occlusion mask, and decodes the fused volume into one UV field per head.
Our contributions are:
\begin{itemize}
    \item We formulate model-based pose estimation as direct regression of a full-cube UV field over a normalized object voxel volume, which supervises every voxel, including empty and hidden ones, with a smooth target grounded in camera projection geometry.
    \item We address the correspondence ambiguity of symmetric and heavily occluded objects with multi-head prediction: each head is supervised only near its own reference viewpoint, and the visible mask selects a head at test time.
    \item Empirically, our method achieves the best RGB ADD-based accuracy across Toys4K occlusion levels and the highest mean AR on the seven-dataset BOP scene validation suite, with competitive efficiency.
\end{itemize}

\section{Related work}
\paragraph{Novel-object and model-based pose estimation.} Methods that generalize to unseen objects differ mainly in the object-side prior they assume.
Reference-based systems rely on support images, videos, or reconstructions \cite{sun2022onepose,he2023oneposepp,liu2022gen6d,he2022fs6d,nguyen2024nope,liu2025one2any}.
Model-based systems use a CAD model, typically through rendered templates, template matching or retrieval, and render-and-compare refinement \cite{nguyen2022templates,labbe2022megapose,wen2024foundationpose,ausserlechner2024zs6d,lin2024sam,caraffa2024freeze}.
Recent RGB pipelines build 2D--3D correspondences from foundation features or learned correspondence refinement \cite{ornek2024foundpose,nguyen2024gigapose,moon2024genflow,moon2025co,liu2025picopose,moroz2026opformer}, regress pose with multi-view geometry-aware networks \cite{chen2026posegam}, or diffuse over template camera rays \cite{huang2025raypose}; the BOP 2024 report~\cite{nguyen2025bop2024} summarizes the current state.
Our method uses no template retrieval or matching: the model is rendered offline to encode it as a native 3D latent, and a single forward pass predicts the dense volumetric correspondence; at test time, only one silhouette per head is rendered for head selection.

\paragraph{Correspondence representations in pose estimation.} Object coordinates and 2D--3D correspondences are a standard interface for 6D pose.
Earlier pipelines regressed object coordinates, voted for keypoints, or matched templates \cite{brachmann2014learning,brachmann2016uncertainty,doumanoglou2016recovering,hinterstoisser2011multimodal,hinterstoisser2013model,rad2017bb8,tekin2018yolo6d,kehl2017ssd6d}.
Later RGB methods for known objects predict keypoint fields, dense object coordinates, or surface codes \cite{peng2019pvnet,li2019cdpn,park2019pix2pose,zakharov2019dpod,haugaard2022surfemb,wang2021gdr,su2022zebrapose}, refine the pose by iterative render-and-compare \cite{li2018deepim,manhardt2018deepposerefine,labbe2020cosypose}, or fuse depth in RGB-D variants \cite{wang2019densefusion,he2020pvn3d,he2021ffb6d}.
NOCS \cite{wang2019nocs} maps observed pixels to a normalized object coordinate space for category-level pose, and recent methods densify the correspondences with front and back surfaces \cite{wang2025hccepose} or predict object coordinates for 3D query points in the camera frustum \cite{huang2022ncf}.
These methods map the observation to the object; we reverse the direction and predict, for every point of a fixed grid in the normalized object frame, including empty and hidden ones, where it projects in the image.
Several of them also predict a visible mask in the image \cite{li2019cdpn,wang2021gdr}; we instead predict, per voxel, whether its projection is visible, and use it only as auxiliary supervision.

\paragraph{Pose ambiguity.}
Symmetry and occlusion make pose ambiguous from a single image \cite{meden2026bopdistrib}, giving a regression model several valid targets per input. Symmetry-aware losses regress the closest equivalent target \cite{park2019pix2pose,wang2021gdr} but rely on annotated symmetries and miss occlusion-induced ambiguity \cite{manhardt2019explaining,hsiao2024confronting}. Distribution models represent all plausible correspondences or poses \cite{hodan2020epos,haugaard2022surfemb,murphy2021implicit,haugaard2023spyropose,hsiao2024confronting}, at the cost of sampling or search at inference. Template pipelines keep several top-scoring rendered candidates through refinement as multiple hypotheses \cite{labbe2022megapose,moon2024genflow,ornek2024foundpose,moon2025co,pakdamansavoji2026waldo}, which multiplies the test-time cost. Multiple-choice learning trains several regression heads with a winner-take-all loss, where each target supervises only the head that predicts it best \cite{guzman2012multiple,rupprecht2017learning,letzelter2024winner,manhardt2019explaining}; this assignment follows the predictions, so some heads can go unused, and relaxing it pulls the heads back toward the mean \cite{rupprecht2017learning,perera2024annealed}. We also use several heads, but assign their targets by a fixed partition of viewing directions, independent of the predictions.

\paragraph{Object-centric 3D priors.} Structured 3D latents from recent generative models provide compact structural and local object features \cite{xiang2024trellis,xiang2025native}, and single-image and sparse-view reconstruction \cite{liu2023zero123,hong2024lrm,long2024wonder3d,chang2025reconviagen} can supply an object model when no CAD model is available.
CUPID \cite{huang2025cupid} is the closest to ours: it generates the object and a UV-field pose jointly from a single image, whereas we assume a known object model and regress the field directly, which lets us focus on the pose estimation task and solve it faster.

\section{Method}
\label{sec:method}
\begin{figure*}[t]
    \centering
    \includegraphics[width=\linewidth]{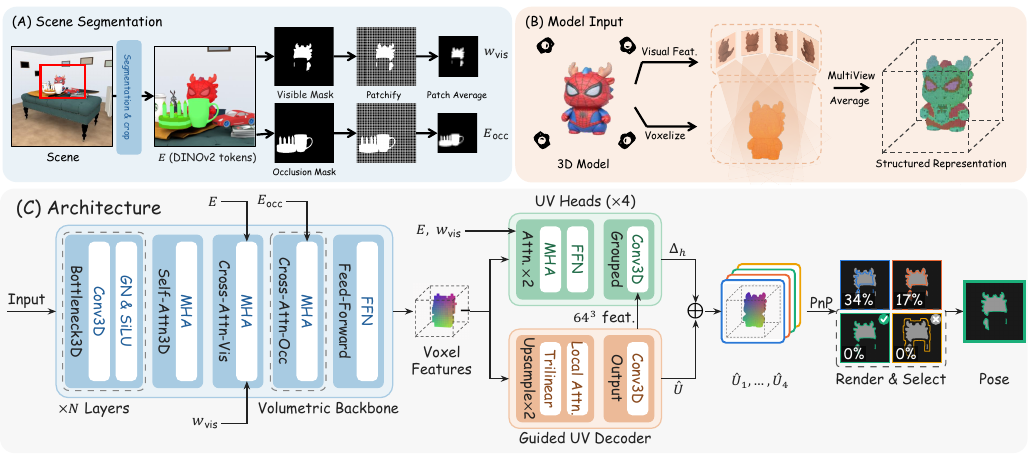}
    \caption{\textbf{Overview.} (A) Mask cues from the segmented crop. (B) Voxel representation of the object model. (C) $N$ volumetric blocks fuse the voxels with DINOv2 tokens $E$ and mask cues $w_{\mathrm{vis}}$, $E_{\mathrm{occ}}$ (dashed: optional). Four heads add residuals $\Delta_h$ to the base field $\hat U$; each field gives a pose by PnP, and the rendering that best covers the visible mask (numbers: uncovered share) is selected.}
    \label{fig:overview}
\end{figure*}

\subsection{Problem formulation}

Given a single RGB crop of an object, a 3D object model, a visible-region mask $M_{\mathrm{vis}}$ (visible mask for short), and an optional occlusion mask $M_{\mathrm{occ}}$, our goal
is to estimate the camera pose relative to the object.
We represent pose by a dense UV field over a normalized object voxel volume.

\paragraph{Normalized object volume.}
We place each object in a normalized coordinate frame via a similarity transform
$T_o$ that maps metric object coordinates into a unit cube. Within this cube we
define a uniform voxel grid with $D^3$ voxels and centers $\{x_p\}_{p=1}^{D^3}$
in normalized coordinates. This shared space is the prediction support for all objects and views.

\paragraph{UV field as prediction target.}
For each voxel center $x_p$, the UV field assigns the normalized image coordinate
$(u,v)$ at which $x_p$ projects in the image.
Given the ground-truth camera model in normalized coordinates $P^* = K[R \mid t] \circ T_o^{-1}$, the target UV value at voxel $p$ is
\begin{equation}
    U^*(p) \;:=\; \Pi_{P^*}(x_p), \quad p = 1,\ldots,D^3,
    \label{eq:uv_target}
\end{equation}
where $\Pi_{P^*}(\cdot)$ denotes perspective projection followed by normalization
to the image crop coordinate system.
The model predicts $\hat{U}(p)$ for each voxel; pose is then recovered from these predictions as described below.

\paragraph{Pose recovery.}
Given the predicted field $\hat{U}$, the pose is recovered by fitting a camera model
to the dense 3D--2D correspondences $\{(x_p,\, \hat{U}(p))\}$:
\begin{equation}
    \hat{P} = \arg\min_{P} \sum_{p=1}^{D^3} \left\| \Pi_P(x_p) - \hat{U}(p)
    \right\|_2^2.
    \label{eq:pose_recovery}
\end{equation}
When intrinsics are known, we fix $K$ and solve for $(R, t)$ with EPnP~\cite{lepetit2009ep} inside RANSAC~\cite{fischler1981random}, followed by reprojection-error refinement. When intrinsics are unknown, we estimate the full projection matrix by DLT~\cite{hartley2004multiple} and recover $(K, R, t)$ by RQ decomposition.
The metric pose is then obtained by composing $\hat{P}$ with $T_o$.

When depth is available, we optionally refine the recovered pose with a coarse-to-fine ICP pipeline \cite{chen1992icp,besl1992icp} that aligns object surface points to masked depth observations, treating depth as a downstream refinement signal only.

\subsection{Architecture}
\label{sec:architecture}

Our method encodes the 3D object model and the image into a shared volumetric
representation, then decodes it into a dense UV field. \Cref{fig:overview}
gives an overview.

\paragraph{Object model encoding.}
We encode the object model using a pretrained TRELLIS encoder~\cite{xiang2024trellis, xiang2025native}, which represents each object as two feature sets.
The first is a dense latent grid $S \in \mathbb{R}^{D_c^3 \times C_S}$ at a coarse resolution, capturing global geometry.
The second is a set of sparse local features $L \in \mathbb{R}^{D^3 \times C_L}$ on the occupied voxels of a finer grid (zero elsewhere), capturing surface appearance and fine shape detail.
To build the initial voxel volume, we max-pool $L$ to the coarse $D_c^3$ grid, concatenate with $S$ at each voxel, project to backbone width $C$, and add a fixed 3D sinusoidal positional encoding, giving $V^0 \in \mathbb{R}^{D_c^3 \times C}$.

\paragraph{Image encoding.}
We extract patch features from the RGB crop using DINOv2~\cite{oquab2024dinov2}, discard the prefix tokens, project to backbone width $C$, and add a fixed 2D sinusoidal positional encoding on patch locations, giving image tokens $E \in \mathbb{R}^{N_I \times C}$.

\paragraph{Volumetric backbone.}
The backbone refines the voxel volume through $N$ sequential blocks; the first two and last two also start with a residual 3D convolutional bottleneck (dashed in \cref{fig:overview}). Each block applies three attention steps in sequence, each as a residual update, followed by a single feed-forward network $\phi$:
\begin{equation}
    V^{b+1} = \phi\big(f_{\mathrm{occ}}\big(f_{\mathrm{vis}}\big(f_{\mathrm{self}}(V^b),\, E,\, w_{\mathrm{vis}}\big),\, E_{\mathrm{occ}}\big)\big),
\end{equation}
where $V^b \in \mathbb{R}^{D_c^3 \times C}$ and the steps are defined as follows.

\textit{Self-attention} $f_{\mathrm{self}}$. Each voxel attends to all other
voxels, propagating global geometric context through the volume.

\textit{Visibility-gated cross-attention} $f_{\mathrm{vis}}$. Each voxel attends to
image tokens $E$, with attention weights multiplied by soft patch weights
$w_{\mathrm{vis}} \in [0,1]^{N_I}$ derived from $M_{\mathrm{vis}}$. This
concentrates image evidence on patches that directly observe the object and
down-weights regions that are occluded or outside the object boundary.

\textit{Occlusion cross-attention} $f_{\mathrm{occ}}$. Each voxel attends to mask-shape tokens $E_{\mathrm{occ}} \in \mathbb{R}^{N_I \times C}$ derived from $M_{\mathrm{occ}}$. These tokens encode the spatial layout of occluders from the mask shape alone, without introducing occluder appearance into the volume features.
This step is enabled only when occlusion masks are provided.

\paragraph{UV decoder and visibility head.}
After the final backbone block, we have $V^N$ $\in \mathbb{R}^{D_c^3 \times C}$.
A UV decoder upsamples this to full resolution through two $2\times$ stages using content-adaptive guided upsampling, producing the dense UV field $\hat{U} \in \mathbb{R}^{D^3 \times 2}$.
A lightweight visibility head produces one logit per voxel at coarse resolution, upsampled to $\hat{Z} \in \mathbb{R}^{D^3 \times 1}$; this head is used only for auxiliary training supervision and is discarded at inference.
Pose is recovered from $\hat{U}$ via \cref{eq:pose_recovery}, or from each head's field in \cref{sec:multi-hypothesis}.

\subsection{Training objective}

We train with three loss terms:
\begin{equation}
    \mathcal{L} = \lambda_{\mathrm{uv}}\mathcal{L}_{\mathrm{uv}}
    + \lambda_{\mathrm{cov}}\mathcal{L}_{\mathrm{cov}}
    + \lambda_{\mathrm{vis}}\mathcal{L}_{\mathrm{vis}}.
\end{equation}

\paragraph{UV loss.}
The primary supervision regresses the predicted field $\hat{U}$ to a target field $U^*$:
\begin{equation}
    \mathcal{L}_{\mathrm{uv}} = \frac{1}{D^3}
    \sum_{p=1}^{D^3} \mathrm{SmoothL1}_{\beta(\tau)}\!\left(\hat{U}(p),\,
    U^*(p)\right),
    \label{eq:uv_loss}
\end{equation}
where $U^*$ is the camera-induced field of \cref{eq:uv_target}; \cref{sec:multi-hypothesis} specifies it when several poses explain the image equally well.
We use the Smooth L1 loss \cite{huber1964robust,girshick2015fastrcnn} with a transition parameter $\beta(\tau)$ that decays linearly
with the training step $\tau$.

\paragraph{Coverage loss.}
Pointwise regression alone can produce degenerate fields that map the volume to a narrow image region.
We discourage such fields with a light regularizer on the per-axis spread of the predicted field relative to the target field $U^*$:
\begin{equation}
    \mathcal{L}_{\mathrm{cov}} =
    \max_{a \in \{u,v\}} \left|\log
    \frac{\sigma^{a}_{\mathrm{pred}} + \delta}{\sigma^{a}_{\mathrm{gt}} + \delta}
    \right|,
\end{equation}
where $\sigma^{a}_{\mathrm{pred}}$ and $\sigma^{a}_{\mathrm{gt}}$ are the standard deviations of the $a$-coordinate of $\hat{U}$ and $U^*$ over the grid, and $\delta$ is a small constant. It penalizes a spread that is too narrow or too wide.

\paragraph{Visibility loss.}
Under occlusion, visible voxels can be matched to image evidence directly, whereas occluded voxels have no match and must be extrapolated from the visible ones through the smooth structure of the field; without guidance, the network may try to match them anyway and corrupt the field.
We address this with auxiliary supervision on the visibility logits $\hat{Z}$.
The visibility target $Z^*(p)$ is obtained by sampling the visible-region mask at the target projection of each voxel:
\begin{equation}
    Z^*(p) = M_{\mathrm{vis}}\!\left(U^*(p)\right),
\end{equation}
so a voxel is labeled positive only when its projection falls on the visible object region.
The loss $\mathcal{L}_{\mathrm{vis}}$ is the binary cross-entropy between $\hat{Z}$ and $Z^*$, with the positive class reweighted to compensate for the sparsity of visible voxels.

\subsection{Pose ambiguity and multi-head prediction}
\label{sec:multi-hypothesis}

\paragraph{Ambiguous targets.} Regression needs one target per input, but a symmetric object offers several.
Each symmetry $g$ in the set $\mathcal{G}_o$ of the object (discrete symmetries or finite samples of continuous symmetries; see the training details in \cref{sec:app-training-details}) maps the ground-truth pose to a \emph{legal pose} that explains the image equally well, with its own target field $U^*_g(p) = \Pi_{P^*}(g \cdot x_p)$.

\begin{figure}[t]
    \centering
    \includegraphics[width=\linewidth,trim=0 0.7bp 0 0,clip]{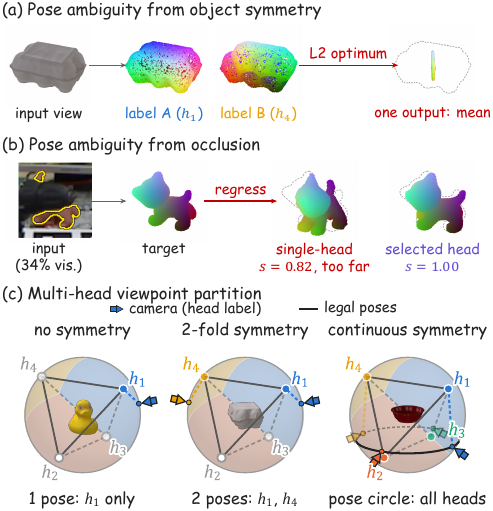}
    \caption{\textbf{Pose ambiguities caused by object symmetry and occlusion, and how multi-head prediction addresses this problem.} In (a) and (b), each voxel is drawn at its UV coordinates and colored by its 3D normalized object coordinates. (a) The egg box has two legal poses due to symmetry and thus two sets of UV labels. Minimizing the L2 distance to both labels shrinks the UV field toward the object center. (b) For the partially occluded cat toy (yellow: visible mask), pose ambiguity also makes the single-head UV prediction shrink (measured by scale $s$ in \cref{sec:multi-gain}), leading to over-estimated depth. In comparison, the head selected by our multi-head model barely shrinks and matches the true silhouette (dashed). (c) Each head owns the viewing directions near its tetrahedral anchor; cameras mark the legal viewpoints each head uses as label, and grey heads have no label and receive no loss.}
    \label{fig:multihead-detail}
\end{figure}

A pose annotation may choose any of the legal poses, which leads to conflicting supervision across the dataset, and a single output may regress to their average, which collapses to an invalid UV field (\cref{fig:multihead-detail}a).

\paragraph{Symmetry-aware loss and its limits.} A common remedy~\cite{xiang2018posecnn,park2019pix2pose,wang2021gdr} supervises with the legal target closest to the prediction, \ie, takes the minimum of \cref{eq:uv_loss} over the targets $U^*_g$, $g\in\mathcal{G}_o$; we train our single-head model this way.
It reduces the conflicts, but the target follows the current prediction instead of being fixed by the input, so it moves during training and the output can still be pulled toward several legal targets.
It also only covers the ambiguity listed in $\mathcal{G}_o$, whereas symmetry annotations can be incomplete, and occlusion can make even a non-symmetric object fit the observation in several poses; the average is then a shrunken field, whose pose is too far (\cref{fig:multihead-detail}b, \cref{sec:multi-gain}).

\paragraph{Multi-head prediction with partitioned viewpoint regions.} We divide the legal poses among several output heads by a pre-assigned rule.
We design four output heads, where each has a reference viewpoint (its anchor): a vertex of a regular tetrahedron fixed in the object frame. A head owns the region of viewing directions closest to its anchor. The partitioning is visualized in \cref{fig:multihead-detail}c.
A legal pose supervises only the head whose region contains its camera center. If several legal poses fall in one region, the one closest to the anchor is used, with ties broken by the smallest in-plane roll. A head without a legal pose in its region is not supervised.

The target of each head is thus set by the label alone, which does not move during training, and unlike winner-take-all training~\cite{guzman2012multiple,rupprecht2017learning,manhardt2019explaining}, no head is starved of training data or collapses onto another.
The rule also needs no complete $\mathcal{G}_o$. When several poses fit the image without being annotated as symmetries, for example because occlusion hides the part that distinguishes them, each label still supervises only the head of its own region, so poses in different regions never compete for the same head (\cref{sec:multi-gain}).

The four heads are lightweight. Head $h$ outputs a residual $\Delta_h$ added to the base field, $\hat{U}_h=\hat{U}+\Delta_h$; each refines the backbone features with cross-attention to the image tokens and a light 3D decoder conditioned on the shared decoder features, adding 1.5\% parameters in total.

\paragraph{Selection at test time.} Each head yields a pose by \mbox{PnP-RANSAC}. We measure the share of the visible mask that the rendered CAD silhouette leaves uncovered; rendered area outside the mask is not penalized, since it may be occluded. Heads with nearly the lowest uncovered share form a shortlist, resolved by agreement between rendered contour orientations and image gradients along the mask boundary.
It needs no learned scorer and adds one rendering per head.
\begin{table*}[t]
    \centering
    \scriptsize
    \renewcommand{\arraystretch}{1.0}
    \setlength{\tabcolsep}{3.6pt}
    \caption{\textbf{Toys4K results (100 objects, 5 views) under four occlusion ratios.} Rotation in degrees; translation in normalized object units; all runtimes measured on one NVIDIA H200 GPU. ADD and ADD-S: AUC (\%). Ours: single-head model.}
    \label{tab:toys4k-main}

    \resizebox{0.95\linewidth}{!}{%
    \begin{tabular}{ccl*{8}{c}}
        \toprule
        \multirow{2}{*}{Occlusion} & \multirow{2}{*}{Type} & \multirow{2}{*}{Method} & \multicolumn{4}{c}{Pose Error $\downarrow$} & \multicolumn{3}{c}{Accuracy $\uparrow$} & \multirow{2}{*}{Time (s) $\downarrow$} \\
        \cmidrule(lr){4-7}\cmidrule(lr){8-10}
         &  &  & $R_{\mathrm{mean}}$ & $R_{\mathrm{med}}$ & $t_{\mathrm{mean}}$ & $t_{\mathrm{med}}$ & ADD & ADD-S & ADD-$0.1d$ &  \\
        \midrule
        \multirow{5}{*}{0\%} & \multirow{3}{*}{RGB} & RGBTrack~\cite{guo2025rgbtrack} & 40.30 & 7.71 & 0.24 & 0.11 & 21.48 & 43.46 & 40 & 4.39 \\
         &  & FoundPose~\cite{ornek2024foundpose} & \underline{13.12} & \underline{3.24} & \underline{0.11} & \underline{0.07} & \underline{27.93} & \underline{65.30} & \underline{80} & \underline{0.93} \\
         &  & Ours & \textbf{11.71} & \textbf{3.02} & \textbf{0.09} & \textbf{0.03} & \textbf{55.95} & \textbf{74.97} & \textbf{87} & \textbf{0.08} \\
        \cmidrule(l){2-11}
         & \multirow{2}{*}{RGB-D} & FoundationPose~\cite{wen2024foundationpose} & 14.93 & \textbf{1.03} & \textbf{0.01} & \textbf{0.01} & \textbf{80.25} & \textbf{91.76} & 90 & 0.63 \\
         &  & Ours + ICP & \textbf{7.38} & 1.89 & 0.02 & \textbf{0.01} & 72.19 & 88.80 & \textbf{95} & \textbf{0.16} \\
        \midrule
        \multirow{5}{*}{25\%} & \multirow{3}{*}{RGB} & RGBTrack~\cite{guo2025rgbtrack} & 62.50 & 27.15 & 0.26 & 0.15 & 15.05 & 38.33 & 37 & 5.01 \\
         &  & FoundPose~\cite{ornek2024foundpose} & \underline{14.77} & \underline{4.38} & \underline{0.12} & \underline{0.09} & \underline{17.96} & \underline{56.61} & \underline{68} & \underline{0.92} \\
         &  & Ours & \textbf{13.10} & \textbf{3.31} & \textbf{0.10} & \textbf{0.02} & \textbf{53.16} & \textbf{75.24} & \textbf{84} & \textbf{0.09} \\
        \cmidrule(l){2-11}
         & \multirow{2}{*}{RGB-D} & FoundationPose~\cite{wen2024foundationpose} & 25.44 & 2.53 & 0.07 & \textbf{0.01} & 64.19 & 80.85 & 81 & 0.63 \\
         &  & Ours + ICP & \textbf{9.90} & \textbf{1.21} & \textbf{0.04} & \textbf{0.01} & \textbf{72.65} & \textbf{84.34} & \textbf{95} & \textbf{0.15} \\
        \midrule
        \multirow{5}{*}{50\%} & \multirow{3}{*}{RGB} & RGBTrack~\cite{guo2025rgbtrack} & 81.92 & 85.81 & \underline{0.73} & 0.31 & 6.64 & 20.97 & 17 & 6.52 \\
         &  & FoundPose~\cite{ornek2024foundpose} & \underline{60.47} & \underline{42.85} & 1.26 & \underline{0.20} & \underline{8.44} & \underline{27.50} & \underline{25} & \underline{0.83} \\
         &  & Ours & \textbf{16.55} & \textbf{7.59} & \textbf{0.29} & \textbf{0.09} & \textbf{21.57} & \textbf{50.94} & \textbf{61} & \textbf{0.10} \\
        \cmidrule(l){2-11}
         & \multirow{2}{*}{RGB-D} & FoundationPose~\cite{wen2024foundationpose} & 52.14 & 8.88 & \textbf{0.12} & 0.02 & 45.51 & 67.17 & 65 & 0.63 \\
         &  & Ours + ICP & \textbf{16.91} & \textbf{7.01} & \textbf{0.12} & \textbf{0.01} & \textbf{55.36} & \textbf{72.18} & \textbf{78} & \textbf{0.17} \\
        \midrule
        \multirow{5}{*}{75\%} & \multirow{3}{*}{RGB} & RGBTrack~\cite{guo2025rgbtrack} & 127.85 & 135.22 & \textbf{0.73} & \underline{0.46} & 0.00 & 1.55 & 0 & 5.51 \\
         &  & FoundPose~\cite{ornek2024foundpose} & \underline{89.88} & \underline{86.60} & 1.30 & 0.73 & \underline{0.41} & \underline{4.34} & \underline{4} & \underline{0.87} \\
         &  & Ours & \textbf{29.24} & \textbf{11.66} & \underline{0.87} & \textbf{0.25} & \textbf{6.23} & \textbf{24.75} & \textbf{27} & \textbf{0.10} \\
        \cmidrule(l){2-11}
         & \multirow{2}{*}{RGB-D} & FoundationPose~\cite{wen2024foundationpose} & 66.33 & 73.20 & 0.14 & 0.04 & 29.14 & 56.80 & 50 & 0.62 \\
         &  & Ours + ICP & \textbf{37.17} & \textbf{10.73} & \textbf{0.13} & \textbf{0.02} & \textbf{40.27} & \textbf{58.46} & \textbf{56} & \textbf{0.16} \\
        \bottomrule
    \end{tabular}%
    }
\end{table*}

\subsection{Training}

\paragraph{Object-centric stage.}
The first stage trains the single-head model on a large corpus of approximately 500K high-quality 3D assets~\cite{xiang2024trellis} drawn from Objaverse-XL~\cite{deitke2023objaversexl}, ABO~\cite{collins2022abo}, 3D-FUTURE~\cite{fu20213dfuture}, and HSSD~\cite{khanna2023hssd}.
We apply camera-aware image augmentation, including random crop-and-rescale, in-plane rotation, and translation, while updating the camera parameters so that the UV target remains geometrically consistent with the augmented view.
We then apply synthetic occlusion to the rendered crop.
Occluders are pasted object silhouettes or object-aware random blobs.

\paragraph{Scene adaptation stage.}
The second stage fine-tunes from the object-centric checkpoint on approximately 2M rendered scene images from the MegaPose dataset~\cite{labbe2022megapose}, generated from GSO~\cite{downs2022google} and ShapeNet~\cite{chang2015shapenet} objects.
A square crop centered on the amodal bounding box of the target object is used as the RGB input, with camera intrinsics recomputed for the cropped frame.
The visible-region and occlusion masks are obtained from instance segmentation annotations and depth information.
The four-head model (\cref{sec:multi-hypothesis}) is then fine-tuned from the resulting checkpoint. Training all stages takes about seven days on eight RTX 5090 GPUs.

\section{Experiments}
\label{sec:experiments}
\subsection{Datasets and metrics}

\textbf{Datasets.} We use two main benchmarks: Toys4K~\cite{stojanov2021using} for controlled single-object occlusion and a seven-dataset BOP validation suite~\cite{hodan2018bopbenchmark,hodan2024bop} covering LM-O~\cite{brachmann2014learning}, T-LESS~\cite{hodan2017tless}, TUD-L~\cite{hodan2018bopbenchmark}, IC-BIN~\cite{doumanoglou2016recovering}, ITODD~\cite{drost2017itodd}, HB~\cite{kaskman2019homebreweddb}, and \mbox{YCB-V}~\cite{xiang2018posecnn} for standardized real-scene evaluation.

\textbf{Metrics.} We report direct pose metrics including mean and median rotation and translation errors, ADD and \mbox{ADD-S} AUC~\cite{xiang2018posecnn}, ADD-$0.1d$~\cite{he2023oneposepp,he2022fs6d,wen2024foundationpose}, and runtime.
When intrinsics are estimated, we additionally report focal length, principal point, and reprojection errors.
For BOP-style evaluation, we report Average Recall (AR) over the VSD, MSSD, and MSPD metrics introduced in the BOP challenge~\cite{hodan2018bopbenchmark,hodan2024bop}.

\subsection{Toys4K object-level results}
We evaluate on 100 Toys4K objects with five viewpoints per object. Each rendered view is tested under 0\%, 25\%, 50\%, and 75\% synthetic occlusion using the same image crops, target object instances, object models, and \mbox{occlusion} patterns for all methods. This setting isolates how pose accuracy changes as visible object evidence is reduced.
We compare against RGBTrack~\cite{guo2025rgbtrack}, FoundPose~\cite{ornek2024foundpose}, and~FoundationPose~\cite{wen2024foundationpose}.

\begin{figure*}[t]
    \centering
    \includegraphics[width=\linewidth]{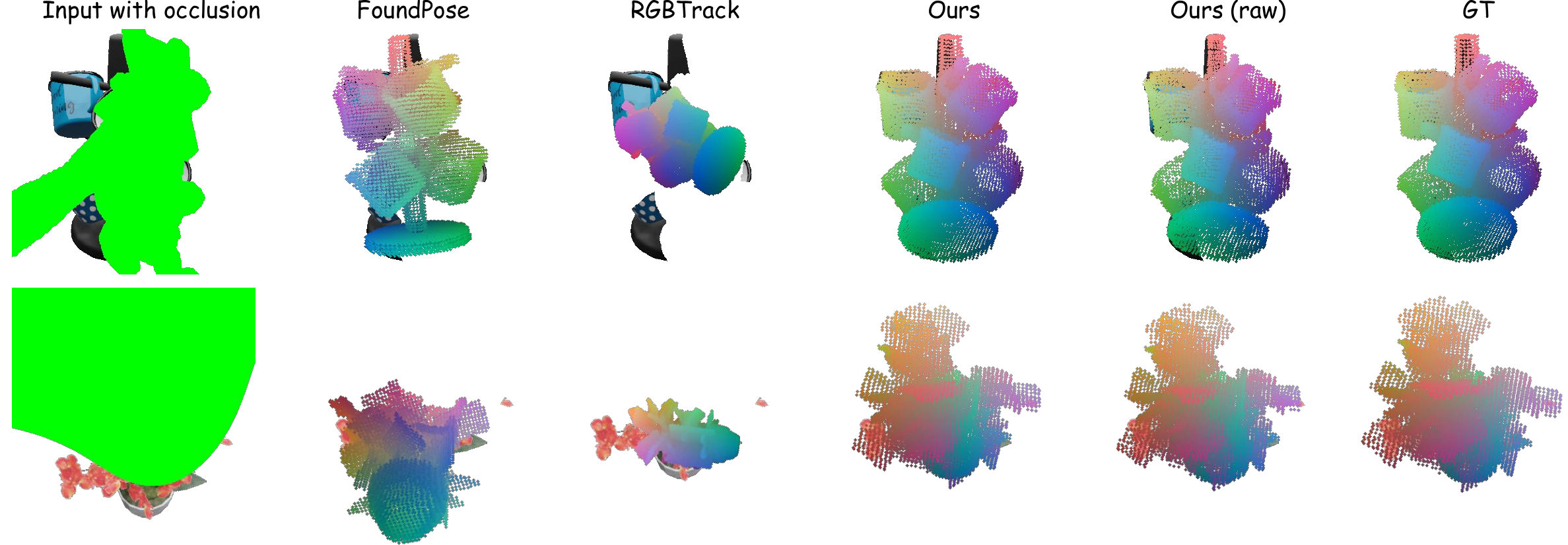}
    \caption{\textbf{Toys4K examples under heavy occlusion.} Two different objects. As in \cref{fig:multihead-detail}, each panel draws every occupied voxel of the object volume at its image position, colored by its 3D normalized object coordinate: FoundPose, RGBTrack, Ours, and GT project the voxels with the respective pose, and Ours (raw) places them at the UV field predicted by our network before PnP. A correct pose reproduces the GT panel in shape, orientation, and colors. Both baselines fail on these inputs, whereas ours matches GT; its raw field also places the occluded voxels, which have no image evidence, where GT does. More examples are in \cref{sec:app-qualitative-uv}.}
    \label{fig:toys4k-qualitative}
\end{figure*}

\Cref{tab:toys4k-main} reports RGB-only and RGB-D results under the same occlusion protocol, and \cref{fig:toys4k-qualitative} shows two examples under heavy occlusion.

\begin{table}[t]
    \centering
    \small
\caption{\textbf{Component ablation at 25\% occlusion} on 500 samples, with intrinsics and extrinsics jointly estimated by DLT; $f$: mean of the $f_x$ and $f_y$ errors; w/o full-cube sup.\ supervises only occupied voxels. Single-head model; lower is better.}
    \label{tab:ablation-object}
    \setlength{\tabcolsep}{2pt}
    \begin{tabular}{lccccc}
        \toprule
        Variant & Rot.\ ($^\circ$) & Trans. & $f$ (\%) & PP (px) & Reproj.\ (px) \\
        \midrule
        Ours & \textbf{13.84} & \underline{0.62} & \textbf{15.36} & \textbf{48.50} & \textbf{13.19} \\
        w/o texture & 23.64 & \textbf{0.60} & 16.70 & 55.86 & 21.57 \\
        w/o full-cube sup. & 24.94 & 1.02 & 26.97 & 88.84 & 21.63 \\
        w/o dual mask & \underline{15.06} & 1.34 & \underline{16.31} & 52.03 & \underline{14.10} \\
        w/o vis.\ loss & 15.56 & 0.65 & 16.34 & \underline{49.72} & 15.36 \\
        \bottomrule
    \end{tabular}
\end{table}

In the RGB-only setting, our method is consistently strong and achieves the best ADD-based accuracy across all occlusion ratios.
RGBTrack degrades sharply as occlusion grows because its interpolated depth cues become unreliable, and FoundPose, stable at moderate occlusion, also fails under heavy occlusion.
In the RGB-D setting, the depth-refined variant gives the best accuracy under occlusion, while trailing FoundationPose on ADD AUC and ADD-S AUC in the clean setting.
Ours has the lowest runtime in both settings.

\begin{figure*}[t]
    \centering
    \includegraphics[width=\linewidth,trim=0 3.2bp 0 0,clip]{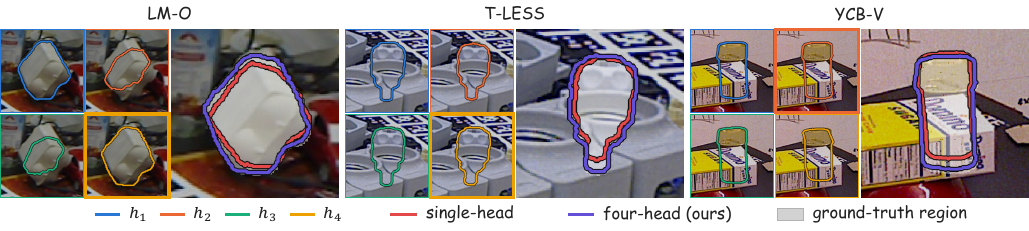}
    \caption{\textbf{BOP examples.} Each contour is the outline of the object model rendered with an estimated pose; the closer it follows the object (grey: GT region), the more accurate the pose. Grid: the pose of each head (thick frame: selected). Large tile: single-head \vs selected four-head pose; the single-head contour is smaller than the GT region, \ie, the pose is too far.}
    \label{fig:qualitative}
\end{figure*}

\begin{table}[t]
    \centering
    \caption{\textbf{Comparison with CUPID~\cite{huang2025cupid} on Toys4K}, with CUPID's or the GT voxel as the object prior of our single-head model. $f$: mean $f_x$/$f_y$ error; our CUPID-voxel time includes its Stage-1.}
    \label{tab:cupid-comparison}
    \setlength{\tabcolsep}{3pt}
    \resizebox{\columnwidth}{!}{%
    \begin{tabular}{lccccc}
        \toprule
        Method & $R$ mean/med & $t$ mean/med & $f$ (\%) & reproj. (px) & Time (s) \\
        \midrule
        CUPID~\cite{huang2025cupid} & 47.83 / 20.09 & 1.42 / 0.47 & 44.06 & 109.44 & 1.18 \\
        Ours (CUPID voxel) & 16.99 / \phantom{0}5.75 & 0.55 / 0.21 & 17.59 & 14.43 & 1.27 \\
        Ours (GT voxel) & \textbf{\phantom{0}8.95} / \textbf{\phantom{0}3.90} & \textbf{0.45} / \textbf{0.17} & \textbf{13.56} & \textbf{7.27} & \textbf{0.10} \\
        \bottomrule
    \end{tabular}%
    }
\end{table}

\begin{table*}[t]
    \centering
    \caption{\textbf{Scene-level BOP comparison:} AR (\%) on seven datasets, their mean, and runtime per image (s; ours on one RTX 3090).}
    \label{tab:scene-bop}
    \begin{tabular*}{0.98\textwidth}{@{\extracolsep{\fill}}l c c c c c c c | c c}
        \toprule
        Method & LM-O & T-LESS & TUD-L & IC-BIN & ITODD & HB & YCB-V & Mean & Time (s) \\
        \midrule
        ZS6D~\cite{ausserlechner2024zs6d} & 29.8 & 21.0 & -- & -- & -- & -- & 32.4 & -- & -- \\
        MegaPose~\cite{labbe2022megapose} & 22.9 & 17.7 & 25.8 & 15.2 & 10.8 & 25.1 & 28.1 & 20.8 & 15.47 \\
        GenFlow~\cite{moon2024genflow} & 25.0 & 21.5 & 30.0 & 16.8 & 15.4 & 28.3 & 27.7 & 23.5 & 3.84 \\
        GigaPose~\cite{nguyen2024gigapose} & 29.9 & 27.3 & 30.2 & 23.1 & 18.8 & 34.8 & 29.0 & 27.6 & \textbf{0.38} \\
        FoundPose~\cite{ornek2024foundpose} & 39.7 & 33.8 & 46.9 & 23.9 & 20.4 & 50.8 & 45.2 & 37.2 & 1.69 \\
        Co-op~\cite{moon2025co} & \underline{59.7} & 59.2 & 64.2 & 45.8 & \textbf{39.1} & \textbf{78.1} & 62.6 & 58.4 & 0.98 \\
        Ours (single-head) & 59.0 & \underline{66.3} & \underline{66.7} & \underline{54.5} & 36.6 & 69.1 & \underline{71.1} & \underline{60.5} & \underline{0.73} \\
        Ours (four-head) & \textbf{64.4} & \textbf{73.1} & \textbf{70.6} & \textbf{59.9} & \underline{38.0} & \underline{71.6} & \textbf{74.4} & \textbf{64.6} & 0.83 \\
        \bottomrule
    \end{tabular*}
\end{table*}

\subsection{Ablation studies}
\Cref{tab:ablation-object} compares our method against matched variants that remove one component under the 25\% occlusion setting.

\textbf{Texture-aware object input.}
The w/o texture variant removes the local features $L$, which mainly carry appearance along with some fine shape detail, and constructs the initial voxel volume $V^0$ from the coarse latent $S$ alone.
Four of the five errors increase (\eg, the rotation error from 13.84$^\circ$ to 23.64$^\circ$), so the appearance and fine shape detail in $L$ are important for establishing local correspondences.

\textbf{Full-cube supervision.}
Replacing full-cube supervision with occupancy-region supervision gives the largest overall degradation.
The full-cube field gives the solver dense, well-distributed control points, whereas occupied voxels are often only about one percent of the grid, so a few unstable predictions can easily perturb the pose.

\textbf{Dual-mask fusion.}
Removing dual-mask fusion, \ie, the separate $f_{\mathrm{vis}}$ and $f_{\mathrm{occ}}$ steps of \cref{sec:architecture}, collapses the visibility and occlusion pathways.
The resulting model remains competitive on rotation but is less stable in translation, suggesting that separating visible evidence from occlusion structure is important for pose recovery under occlusion.

\textbf{Auxiliary visibility supervision.}
Removing the visibility loss keeps inference unchanged but weakens the learned volumetric representation, so the auxiliary head is useful primarily as a training signal.

\subsection{Comparison to CUPID}
\label{sec:cupid}
To disentangle pose recovery from input voxel quality, we also compare with CUPID~\cite{huang2025cupid}, which jointly models object representation and pose for generative reconstruction. Under a matched Toys4K evaluation protocol, \cref{tab:cupid-comparison} compares three settings: the original CUPID output, our method using the same CUPID-predicted voxel as its object prior, and our method using a ground-truth voxel as an oracle upper bound.

With the same CUPID-predicted voxel, our method substantially reduces rotation, translation, camera-intrinsic, and reprojection errors. Since CUPID also predicts a UV field from the same voxel, the gain comes from regressing the field directly for a given object prior rather than generating it jointly with the object.
The remaining gap to \textit{Ours (GT voxel)} shows that the quality of the single-view reconstructed voxel remains an important bottleneck.

\subsection{BOP scene-level validation}
\Cref{tab:scene-bop} compares our method against prior scene-level systems on the seven BOP datasets, a standardized benchmark for real-scene transfer.
All methods take the same object masks as input, and our model uses no occlusion mask on BOP. As in prior work, runtime is the average time per image; ours is measured on one RTX 3090, whereas GigaPose and Co-op used a V100 and an RTX 3090 Ti, respectively.

On this benchmark, the four-head model reaches the highest mean AR, 64.6, across the seven datasets, compared with 58.4 for Co-op and 60.5 for our single-head model.
It obtains the best results on LM-O, T-LESS, TUD-L, IC-BIN, and YCB-V and ranks second on ITODD and HB.
Both of our models are also faster than Co-op (0.73 and 0.83\,s \vs 0.98\,s); the four heads add 0.10\,s per image.

\subsection{Source of the multi-head gain}
\label{sec:multi-gain}
\begin{figure}[t]
    \centering
    \includegraphics[width=\linewidth,trim=0 0.95bp 0 0,clip]{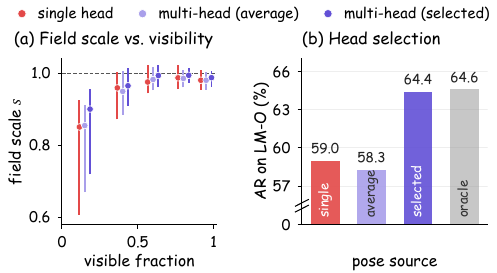}
    \caption{\textbf{Source of the multi-head gain.} (a) Field scale $s$ \vs visible fraction on 1{,}500 non-symmetric test instances (median and inter-quartile range; dashed: no shrinkage). (b) AR on LM-O, with the weights and visible masks of \cref{tab:scene-bop}. Single head: our single-head model; average: the mean field scale (left) and mean AR (right) of the four heads' output from our multi-head model; selected: the multi-head model with our head selection; oracle: selecting the head whose region contains the GT viewpoint.}
    \label{fig:gain-evidence}
\end{figure}

The heads mainly differ in the overall scale $s$ of their fields, which sets the depth of the pose.
We define $s$ as the scale of the 2D similarity transform that best maps the target field to the predicted field over all voxels, $\min_{s,R,b}\sum_{p}\|\hat{U}(p)-(sR\,U^*(p)+b)\|_2^2$ with $R\in SO(2)$; $s<1$ means a shrunken field, which places the pose too far.
This shrinkage comes from averaging: under heavy occlusion, views from different viewpoint regions can explain the same image, and a single regression output moves toward the mean of their labels. Each of our heads is trained only on the labels of its own region, so it averages over fewer conflicting views, and the visible mask then selects the head whose pose covers the observation.
\Cref{fig:gain-evidence}a plots this scale over non-symmetric test instances against the visible fraction.
The average scale across the four heads shrinks as much as the single-head model, showing that the multiple heads are not equally responsible for predicting a certain pose.
The selected head, however, shrinks less at every visibility level (0.99 overall and 0.90 below 30\% visibility), and the margin is largest under heavy occlusion, where the pose ambiguity is the most prominent, showing that the multi-head model with head selection resolves the ambiguity-induced collapse.
\Cref{fig:gain-evidence}b shows a consistent trend on LM-O: the average performance of all heads is no better than the single-head model, whereas the multi-head model with our mask-based head selection gains about five points, on par with the oracle (selecting the head based on GT pose). Each head thus has a distinct working domain, and our selection locates the most suitable head for a given input.
\Cref{fig:qualitative} shows examples on BOP; further analysis is in \cref{sec:app-why-multihead,sec:app-qualitative-uv}.

\section{Conclusion}
\label{sec:conclusion}
We introduced an object pose estimation framework that treats dense 3D--2D correspondence as the central prediction target. Our model predicts a full-cube UV field over a normalized object volume and recovers camera pose with lightweight geometric solvers.
Across controlled Toys4K occlusion tests and scene-level BOP evaluation, the results show that full-cube correspondence prediction provides a robust bridge between object-centric 3D representations and image-conditioned pose recovery.
We further addressed pose label ambiguities hurting regression performance by introducing multi-head prediction with viewpoint partitions to resolve supervision conflicts.
A limitation is that the heads only separate solutions across viewpoint regions: ambiguity within a region, such as the depth of a heavily occluded object, still pulls a head toward an average, so the selected field remains slightly shrunken at low visibility (\cref{fig:gain-evidence}a).

{
    \small
    \bibliographystyle{ieeenat_fullname}
    \bibliography{references}
}

\clearpage
\appendix
\setcounter{dbltopnumber}{3}
\renewcommand{\dbltopfraction}{0.95}
\renewcommand{\dblfloatpagefraction}{0.6}
\makeatletter\setlength{\@dblfptop}{0pt}\makeatother
\setcounter{figure}{0}
\setcounter{table}{0}
\setcounter{equation}{0}
\renewcommand{\theequation}{S\arabic{equation}}
\renewcommand{\thefigure}{S\arabic{figure}}
\renewcommand{\thetable}{S\arabic{table}}
\renewcommand{\theHequation}{S\arabic{equation}}
\renewcommand{\theHfigure}{S\arabic{figure}}
\renewcommand{\theHtable}{S\arabic{table}}
\twocolumn[\centering\Large\textbf{\thetitle}\\\vspace{0.5em}Appendix\\\vspace{1.0em}]
This appendix provides architecture and training details (\cref{sec:app-impl,sec:app-training-details}), pose and camera recovery (\cref{sec:app-camera-recovery}), details of the four-head model (\cref{sec:app-multihead}), an analysis of the four-head gain (\cref{sec:app-why-multihead}), a study of input quality (\cref{sec:app-input-quality}), limitations and future work (\cref{sec:app-limitations-future}), and additional qualitative results (\cref{sec:app-qualitative-uv}).

\section{Architecture details}
\label{sec:app-impl}

\textbf{Normalization.} The normalization $T_o$ translates the object so that the center of its axis-aligned bounding box lies at the origin, and scales it so that the longest side of the box has length one; the object then lies in $[-0.5,0.5]^3$. UV coordinates are normalized to $[-1,1]$ over the image crop.

\textbf{Object latents.} As in TRELLIS~\cite{xiang2024trellis}, the normalized object is voxelized at $64^3$ and rendered from 150 views; DINOv2~\cite{oquab2024dinov2} patch features are projected onto the occupied voxels and averaged over the views, and the pretrained encoders map the occupancy grid and these features to $S$ and $L$. Each object model, including the CAD models of the evaluation datasets, is encoded once offline, which takes about 12\,s per object and is not part of the per-image runtime. We use these latents for two reasons: they are computed from DINOv2 features of the object, the same features that form the image tokens, and the pretrained encoders spare us from training an object encoder from scratch.

\textbf{Backbone details.} The backbone has $N=16$ blocks of width $C=1024$, with 8 attention heads and an MLP ratio of 4. The image tokens are DINOv2 ViT-L/14 features with registers~\cite{darcet2024registers}, computed on a $518{\times}518$ crop, which gives $N_I=37^2$ patch tokens. The first two and the last two blocks also contain the residual 3D convolutional bottlenecks of Sec.~\ref{sec:architecture}, with 256 channels; they stabilize the local spatial structure of the voxel features. The soft weight $w_{\mathrm{vis}}$ of a patch is the average over its pixels of a weight that is one inside $M_{\mathrm{vis}}$ and small but nonzero outside, so background patches are down-weighted rather than removed; it enters the attention as $\log w_{\mathrm{vis}}$ added to the attention logits. $E_{\mathrm{occ}}$ is obtained from $M_{\mathrm{occ}}$ by a convolutional patch embedding on the same patch grid.

\textbf{UV decoder.} A $3{\times}3{\times}3$ convolution first reduces the backbone features to 256 channels, and the two guided upsampling stages have 128 and 64 channels. In each stage, the upsampled features are convolved into a guide feature, from which we predict softmax weights over the seven nearest coarse voxels (the voxel itself and its six face neighbors). The coarse features averaged with these weights are merged with the guide, and a final convolution predicts the two UV channels.

\section{Training details}
\label{sec:app-training-details}

\textbf{Training augmentations.} The scene-adaptation stage adds no synthetic occluders, unlike the object-centric stage. It crops the image around the amodal bounding box of the target, enlarged by a random factor; in its final phase and in the four-head stage, the crop is instead centered on the bounding box of the visible mask, as at inference. The scene background is kept, and we apply random appearance perturbations (brightness, contrast, saturation, blur, and grayscale) and lower the image resolution at random.

\textbf{Scene-adaptation training masks.} The occlusion cue $M_{\mathrm{occ}}$ marks the objects in front of the target. We derive it from the scene segmentation and depth maps: starting from the visible region of the target, we repeatedly add every instance that touches the current region and lies in front of it in depth, so the cue also includes objects that occlude an occluder.

\textbf{Dynamic UV regression loss.} Early in training, a large $\beta$ makes the loss behave like L2, which pulls unstable voxel projections into a coherent range. Later, a small $\beta$ makes it behave like L1, which preserves local correspondence detail once the field is roughly aligned. For the single-head model, $\beta$ decreases linearly early in training and then stays constant.

\textbf{Symmetry target construction.} Each training object is assigned a finite set of discrete symmetry transforms $\mathcal{D}_o$ and, optionally, a set of continuous rotation axes $\mathcal{A}_o$.
The GSO~\cite{downs2022google} and ShapeNet~\cite{chang2015shapenet} objects of the scene-adaptation stage come without symmetry labels, so we label them automatically by rendering. BOP-Distrib~\cite{meden2026bopdistrib} finds the poses that an image cannot distinguish by rendering candidate poses and comparing them with the image; we apply the same idea to the object alone. (i) Each object is rendered from two groups of viewpoints into a silhouette, a depth map, and an unlit color image, so that shading does not affect the comparison. (ii) The candidate symmetry axes are the axes of the normalized frame; since a symmetry axis need not pass through the origin, we also estimate its position. (iii) The object is rotated about each candidate axis by densely sampled angles, and a rotation is accepted if its renderings match the unrotated ones in silhouette, depth, and color for both viewpoint groups. (iv) If nearly all angles are accepted, the axis is labeled as a continuous symmetry; otherwise, it receives the largest $n$-fold group whose rotations are all accepted, down to a 180-degree flip. Since the labels serve training, we also accept approximate symmetries, in which the main body matches and only small parts or markings differ; borderline objects are re-checked with renderings at a higher resolution. Poses that differ only in such small parts are thus treated as equivalent, which is label noise when these parts are visible. The single-head and the four-head model use the same labels. Since the candidate axes are limited to the axes of the normalized frame, some symmetries may be missed.

\textbf{Best-target selection.} For the single-head model, the candidate targets $\mathcal{G}_o$ of the UV loss are the transforms in $\mathcal{D}_o$ and angular samples on every continuous axis in $\mathcal{A}_o$. The target is the candidate with the lowest Smooth L1 loss~\cite{huber1964robust,girshick2015fastrcnn} to the current prediction, the same loss used for optimization. On a continuous axis, every angle gives a legal target, so we search the best angle from coarse to fine: we evaluate the loss on a coarse grid of angles over the full turn, and then on a fine grid around the two best coarse angles.

\textbf{Optimization.} We use AdamW~\cite{loshchilov2019decoupled} without weight decay, a global batch size of 64, and BF16 mixed precision. The learning rate is $10^{-4}$ in the scene-adaptation stage, lowered to $2{\times}10^{-5}$ in its final phase and for the four-head model. Gradients are clipped to the 95th percentile of the last 1{,}000 gradient norms, at most 1.0. We keep an exponential moving average of the weights with decay 0.9999 and use it for all reported results.

\section{Pose and camera recovery}
\label{sec:app-camera-recovery}

\textbf{Correspondences and solvers.} At inference, the input is a square crop centered on the bounding box of the visible mask, enlarged by 1.3 and resized to 518 pixels. Each voxel center is paired with its predicted pixel coordinate, and a uniformly sampled subset of these correspondences is used for PnP, while a second subset is held out for checking the solution. With known intrinsics, the pose is solved by EPnP~\cite{lepetit2009ep} inside RANSAC~\cite{fischler1981random}. With unknown intrinsics, as in the CUPID~\cite{huang2025cupid} comparison and the component ablation, the projection matrix is estimated by DLT~\cite{hartley2004multiple} with the solver of CUPID, the same for every compared setting. Both experiments also report a reprojection error, which projects the ground-truth occupied voxel centers with the recovered camera and compares them with their ground-truth 2D projections. For Ours + ICP, the occupied voxel centers placed with the recovered pose are aligned to the depth points inside the object mask by point-to-point ICP~\cite{besl1992icp}, run from coarse to fine with a decreasing correspondence threshold.

\textbf{CUPID frame alignment.} In the CUPID comparison, the voxel generated by CUPID may lie in a different canonical frame than the GT object. We convert both voxels into occupancy point clouds, choose among the 24 axis-aligned rotations the one with the lowest nearest-neighbor error, estimate scale and translation, and map the cameras estimated in the CUPID voxel frame into the GT frame before computing the errors. The alignment uses only the two voxels, not the image or its pose. It is applied in the same way to the cameras of CUPID and of Ours (CUPID voxel) and changes only the frame used for evaluation.

\textbf{Direct pose regression.} To test the correspondence formulation itself, we replace the UV decoder and PnP with a global camera head on the same backbone, with the same inputs, object latents, and training data. The head regresses the translation, a unit quaternion, and the horizontal and vertical fields of view; translation and fields of view are supervised with the Smooth L1 loss, and rotation with the geodesic angle between the quaternions, using the closest symmetric equivalent of the target for symmetric objects. Although its training loss converges, this variant reaches only 3.2 AR on YCB-V, with mean rotation and translation errors of $24.5^\circ$ and 0.32\,m, against 71.1 and 74.4 for our single- and four-head models (Tab.~\ref{tab:scene-bop}).

\section{Four-head model and selection}
\label{sec:app-multihead}

The shared backbone and the guided UV decoder are those of the single-head model (\cref{sec:app-impl}).

\textbf{Four refinement heads.} Each head refines the backbone features with cross-attention to the image tokens; the image keys and values are shared across heads, while queries, output projections, and feed-forward layers are head-specific, and the residual $\Delta_h$ (Sec.~\ref{sec:multi-hypothesis}) is predicted by a grouped 3D decoder. The four heads add 4.7M parameters to the 321.3M of the single-head model (excluding DINOv2).

\textbf{Supervision per head.} A head receives a target only when a legal pose of the sample falls in its region. Over the training samples of the four-head model, this happens for $h_1$ to $h_4$ in 68.5\%, 67.8\%, 68.3\%, and 68.0\% of the samples. Each head thus receives a comparable amount of supervision. A sample supervises 2.7 heads on average, since a symmetric object has legal poses in several regions.

\textbf{Head selection.} Each head gives a pose through PnP, and the selection checks these four poses against the input in two steps. First, we render the object model with each pose and measure how much of the visible mask the rendered silhouette leaves uncovered. A shrunken field places the pose too far, so the object renders too small and leaves part of the mask uncovered; a silhouette larger than the mask is not penalized, since the mask shows only the visible part of a possibly occluded object. The heads whose uncovered fraction is close to the lowest one form a shortlist. Coverage alone, however, also accepts a pose that is too near, whose larger silhouette covers the whole mask. Second, we therefore compare the rendered contours with the image edges. We take Canny edges~\cite{canny1986computational} in a narrow band around the visible-mask boundary and match each edge pixel to the nearest rendered contour pixel of similar orientation, with orientations taken from the image gradients. Each shortlisted head is scored by the mean truncated distance of these matches, so a contour that is too large or misaligned costs more, and the head with the lowest cost is kept. Ties are resolved by the held-out PnP support, \ie, the fraction of held-out correspondences that reproject close to their predictions.

\section{Analysis of the four-head gain}
\label{sec:app-why-multihead}
This section analyzes why the four-head model is more accurate than the single-head model, extending Sec.~\ref{sec:multi-gain}, in three parts: a single output predicts a UV field that is too small when several poses fit the input, so PnP places the object too far; the four heads reduce this averaging, and selection tends to pick the least shrunken head; and a gap to the best head per instance remains. As in Sec.~4.6, the field scale $s$ is the scale of the 2D similarity transform that best maps the target field onto the predicted one, so $s<1$ means a shrunken field. AR values, including those in \cref{tab:supp-gain-symmetry,tab:supp-per-head}, follow the setting of Fig.~\ref{fig:gain-evidence}b, and field scales and depth errors that of Fig.~6a, all on the five datasets with public GT (LM-O~\cite{brachmann2014learning}, T-LESS~\cite{hodan2017tless}, TUD-L~\cite{hodan2018bopbenchmark}, IC-BIN~\cite{doumanoglou2016recovering}, and YCB-V~\cite{xiang2018posecnn}). Depth errors are signed, positive meaning too far from the camera, and divided by the object diameter $d$.

\textbf{Why a single output places the pose too far.} Suppose that several poses explain an input equally well, for example because the part of the object that would tell them apart is occluded. A network trained with an L2 loss then predicts, for each voxel, the average of the image positions that these poses assign to it. Averaging pulls the voxels toward their common center, so the predicted field is in general smaller than the fields of these poses. More precisely, let $\|G\|$ be the root-mean-square distance of the voxels of a field $G$ from their centroid in the image, and let $G_1,\dots,G_K$ be the fields of the $K$ plausible poses, assumed to have the same size $\|G\|$, as for poses at similar distances. Their average $F=\frac{1}{K}\sum_k G_k$ satisfies
\begin{equation}
\|F\|\le\frac{1}{K}\sum_{k=1}^{K}\|G_k\|=\|G\|
\label{eq:app-dilution}
\end{equation}
by the triangle inequality, with equality only if all $G_k$ are the same. Since the field scale of $F$ with respect to any $G_k$, including the GT field, is at most $\|F\|/\|G\|$, it is below one unless all $G_k$ are the same.
A smaller field means a smaller image of the object, which PnP explains by a larger depth: with a correct rotation, a field of scale $s$ places the object too far by $(\hat{z}-z)/d\approx(1/s-1)\,z/d$, about $0.05d$ for a 1\% shrinkage at the median $z/d$ of 4.6 on these datasets. The argument is idealized, since training uses the Smooth L1 loss. It also concerns only the ambiguity that the labels leave, such as occlusion and unannotated symmetries: annotated symmetries are not averaged, because the single-head loss compares the prediction with the closest symmetric pose (\cref{sec:app-training-details}). The coverage loss does not prevent the shrinkage either: it matches the size of the field, but a blended field of the right size is still not a scaled and rotated copy of the target field, so its field scale stays below one. In the data, both models indeed place objects too far: over all 14{,}377 test instances, the mean signed depth error is $+0.117d$ for the single-head model and $+0.078d$ for the four-head model with our selection, and the median absolute depth error is about ten times the median error parallel to the image plane.

\begin{table}[t]
    \centering
    \small
    \caption{\textbf{Gain by symmetry type}, with the weights of Tab.~\ref{tab:scene-bop}. Each entry is the part of the five-dataset mean AR (\%) that comes from one symmetry class: the AR summed over the class's instances in each dataset, divided by the number of instances in that dataset, and averaged over the five datasets. Each column therefore adds up to the five-dataset mean AR (Total). Single: single-head model; Average: mean over the four heads, \ie, one head drawn at random for each instance; Ours: four-head model with our selection; Best head: most accurate head per instance (uses GT), an upper bound on selecting among the four heads.}
    \label{tab:supp-gain-symmetry}
    \setlength{\tabcolsep}{5pt}
    \begin{tabular*}{\linewidth}{@{\extracolsep{\fill}}l cccc}
        \toprule
        Class (instances) & Single & Average & Ours & \textcolor{gray}{Best head} \\
        \midrule
        None (5{,}747) & 37.45 & 37.94 & 40.11 & \textcolor{gray}{41.54} \\
        Discrete (5{,}066) & 18.48 & 16.66 & 19.82 & \textcolor{gray}{21.32} \\
        Continuous (3{,}564) & 7.58 & 7.60 & 8.54 & \textcolor{gray}{9.07} \\
        \midrule
        Total (14{,}377) & 63.51 & 62.20 & 68.47 & \textcolor{gray}{71.93} \\
        \bottomrule
    \end{tabular*}
\end{table}

\begin{figure*}[t]
    \centering
    \includegraphics[width=\linewidth]{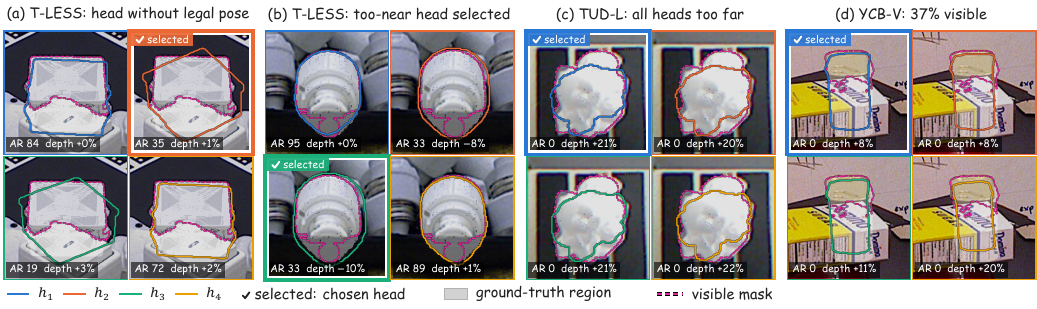}
    \caption{\textbf{Typical failures of the four-head model on BOP.} Each tile shows the pose of one head (thick frame, marked \emph{selected}) over the shaded ground-truth region and the dashed visible mask, with the AR (\%) of that pose and its depth error relative to the GT depth (positive: too far), as in Fig.~\ref{fig:gain-evidence}a. (a) For a discretely symmetric object, the selected head $h_2$ has no legal pose in its region and outputs a rotated pose, while $h_1$ and $h_4$ are correct. (b) Selection picks $h_3$, which is 10\% too near; its larger silhouette also covers the whole visible mask, while $h_1$ and $h_4$ are correct. (c) All heads are about 20\% too far. (d) With 37\% of the object visible, all heads are too far.}
    \label{fig:supp-failures}
\end{figure*}

\textbf{How the four heads reduce the shrinkage.} Each head is trained only with the legal poses in its own viewpoint region, so legal poses from different regions are no longer averaged into one output (Fig.~\ref{fig:multihead-detail}a). For a discretely symmetric object, however, some regions contain no legal pose: on average, only 2.03 of the four heads have one, and the others receive no loss for such inputs. These heads are less accurate (48.4 AR, against 65.6 for heads with a legal pose, averaged over all head--instance pairs). A head picked at random therefore lowers the AR contribution of these objects to the five-dataset mean by 1.8 points relative to the single-head model, whereas our selection raises it by 1.3 points (\cref{tab:supp-gain-symmetry}).

A non-symmetric object has a single legal pose, but under occlusion several poses can explain its visible part. Since each head is trained only on samples whose GT viewpoint lies in its region, it averages over fewer of these poses. On 1{,}500 non-symmetric instances (300 per dataset), the head of the GT region is less shrunken: its median field scale is 0.989, against 0.979 for the mean over the four heads. At test time, the GT region is unknown. On all 5{,}747 non-symmetric instances, all four heads are too far in 57\% of the cases, and selection then picks the least distant head in 59\% of them, against 25\% for a random choice. Selection thus comes close to picking the least shrunken head: the head whose field scale is closest to one, which can only be identified with GT, has a median scale of 0.990 over all instances and 0.916 below 30\% visibility, against 0.988 and 0.900 for the selected head (Fig.~\ref{fig:gain-evidence}a).

\begin{table}[t]
    \centering
    \small
    \caption{\textbf{Accuracy of individual heads.} Four-head weights and visible masks of Tab.~\ref{tab:scene-bop}, 14{,}377 instances of the five datasets; AR is averaged over instances rather than equally over datasets, because some symmetry classes are absent from certain datasets (\mbox{TUD-L} has only non-symmetric objects and LM-O has no continuous symmetry). (a) Mean AR of each head when it is always used; $h_2$ and $h_3$ are less accurate on symmetric objects, which often have no legal pose in their regions. (b) Share of instances (\%) in which each head is the most accurate one, by the region that contains the annotated GT viewpoint (the diagonal is the head trained for that region; ties of 11--14\% are omitted in the region rows and shared equally in the \emph{All} row), and overall share selected by our method.}
    \label{tab:supp-per-head}
    \makebox[\linewidth][l]{(a) Mean AR (\%) of each head}\\[1pt]
    \setlength{\tabcolsep}{4pt}
    \begin{tabular*}{\linewidth}{@{\extracolsep{\fill}}l cccc}
        \toprule
        Instances & $h_1$ & $h_2$ & $h_3$ & $h_4$ \\
        \midrule
        All & 65.1 & 61.4 & 61.3 & 65.5 \\
        No symmetry & 67.1 & 68.3 & 68.9 & 67.1 \\
        Discrete symmetry & 60.7 & 53.3 & 51.8 & 62.5 \\
        Continuous symmetry & 68.1 & 61.6 & 62.5 & 67.1 \\
        \bottomrule
    \end{tabular*}

    \vspace{3mm}
    \makebox[\linewidth][l]{(b) Most accurate head and selection share (\%)}\\[1pt]
    \begin{tabular*}{\linewidth}{@{\extracolsep{\fill}}l cccc}
        \toprule
        Region (instances) & $h_1$ & $h_2$ & $h_3$ & $h_4$ \\
        \midrule
        1 (5{,}119) & \textbf{33.8} & 14.5 & 12.9 & 24.8 \\
        2 (2{,}010) & 12.6 & \textbf{30.0} & 22.9 & 21.1 \\
        3 (2{,}210) & 18.1 & 23.6 & \textbf{26.8} & 18.1 \\
        4 (5{,}038) & 22.9 & 13.6 & 14.3 & \textbf{38.4} \\
        \midrule
        All, ties shared (14{,}377) & 27.9 & 21.0 & 20.0 & 31.1 \\
        Selected by ours (14{,}377) & 28.8 & 21.4 & 19.9 & 29.9 \\
        \bottomrule
    \end{tabular*}
\end{table}

\textbf{Remaining gap.} Choosing the most accurate head for every instance, which requires GT, would add 3.5 AR points to our selection (Best head in \cref{tab:supp-gain-symmetry}; the oracle of Sec.~\ref{sec:multi-gain} instead takes the head of the GT region and reaches 67.4 across the five datasets, below our 68.5). Discretely symmetric objects account for 43\% of this gap; for them, selection picks a head without a legal pose in 25\% of the instances. Non-symmetric objects account for 41\% and continuously symmetric objects for 15\%. No single head is the most accurate on most instances, and our selection chooses each head about as often as that head is the most accurate one (\cref{tab:supp-per-head}), so the remaining errors lie in which head is chosen for a given instance. \Cref{fig:supp-failures} shows typical failures.

\section{Sensitivity to input quality}
\label{sec:app-input-quality}

Our method takes two inputs besides the image: the visible mask and the CAD model from which the object prior is encoded.
We study how their quality affects accuracy on LM-O.
Each perturbation starts from the
visible mask
and the original CAD model so that a single factor is varied at a time, and the full pipeline, including render-based head selection, is kept unchanged unless noted otherwise.

\begin{table}[t]
    \centering
    \small
    \caption{\textbf{Sensitivity to input quality on LM-O} (AR, \%). Only the listed input is degraded; the Original rows are the LM-O entry of Tab.~\ref{tab:scene-bop}. (a) Boundary errors of the visible mask, with strength relative to the square root of the mask area; in the row Bounding box only, the mask is replaced by its filled bounding box and heads are selected by the held-out PnP support. (b) Degraded object models; the degraded model replaces the original one both for the object prior and for render-based head selection. Decimation changes geometry only (colors are re-sampled from the original surface).}
    \label{tab:supp-input-quality}
    \setlength{\tabcolsep}{2.5pt}
    \begin{tabular*}{0.46\linewidth}[t]{@{\extracolsep{\fill}}l r}
        \toprule
        (a) Visible mask & AR \\
        \midrule
        Original & 64.4 \\
        Dilate 2.5\% & 63.0 \\
        Erode 2.5\% & 60.1 \\
        Shift 5\% & 60.3 \\
        Dilate 5\% & 61.3 \\
        Bounding box only & 57.8 \\
        \bottomrule
    \end{tabular*}\hfill
    \begin{tabular*}{0.50\linewidth}[t]{@{\extracolsep{\fill}}l r}
        \toprule
        (b) Object model & AR \\
        \midrule
        Original CAD model & 64.4 \\
        Grayscale texture & 60.7 \\
        Uniform gray (no texture) & 58.9 \\
        Decimated, 2{,}000 faces & 58.7 \\
        Decimated, 500 faces & 48.9 \\
        \bottomrule
    \end{tabular*}
\end{table}
\Cref{tab:supp-input-quality}(a) applies boundary errors to the visible mask.
The visible mask is used in three places: to set the crop, to weight the image tokens, and to select the head. The degraded mask replaces it in all three, so its errors could hurt at each of them. Boundary errors of 2.5--5\% of the mask size nevertheless cost only 1.4--4.3 AR points, and the accuracy stays above that of every compared method on LM-O (at most 59.7 in Tab.~\ref{tab:scene-bop}). Dilation is the mildest error (63.0 and 61.3), since a dilated mask still contains all visible object pixels, whereas erosion and shifts remove some of them. In the last row, the mask is replaced by its filled bounding box, and heads are selected by the held-out PnP support instead of the rendering checks. Our method still reaches 57.8 AR, second only to Co-op~\cite{moon2025co} (59.7) among the other methods. A fine mask therefore improves accuracy but is not required once a bounding box is given, and accuracy decreases gradually as the mask gets worse.

\Cref{tab:supp-input-quality}(b) degrades the object model.
A grayscale or untextured model or a 2{,}000-face mesh reduces AR by 4--6 points, whereas a 500-face mesh reduces it by 15.5 points.
The method therefore tolerates moderate appearance and resolution loss but benefits from an accurate object model, consistent with the CUPID-voxel experiment
in Sec.~\ref{sec:cupid},
where object-prior quality remains a bottleneck.
The geometry encoded in the object latents is faithful: on 596 Toys4K objects, the geometry decoded from the latents differs from the reference geometry by a mean Chamfer distance of 0.0088 object diameters, with an F-score of 99.7\% at 2\% of the diameter. The robustness to degraded object models in \cref{tab:supp-input-quality}(b) comes without targeted augmentation: our training does not perturb the object model.

\section{Limitations and future work}
\label{sec:app-limitations-future}

\textbf{Limitations.} The four heads separate solutions across viewpoint regions, but ambiguity within one region, such as the depth of a heavily occluded object, still pulls a head toward an average, so the selected field remains slightly shrunken at low visibility (Fig.~\ref{fig:gain-evidence}a). Selection by mask coverage and edges leaves room for improvement: choosing the best head per instance would add 3.5 points (\cref{tab:supp-gain-symmetry}). Like other model-based methods, the approach depends on the quality of its inputs, the object model and the visible mask: accuracy degrades gradually under the moderate perturbations of \cref{sec:app-input-quality}, but strongly under severe mesh simplification (500 faces).

\textbf{Future work.} Natural extensions are more diverse candidates, such as the single-head pose or more heads, and a selection learned from the observation. Training with perturbed masks and object models could further reduce the sensitivity to input errors. Finally, the method is single-frame and uses depth only in the optional ICP refinement; depth as a network input and temporal fusion over frames for tracking are further directions.

\section{Additional qualitative results}
\label{sec:app-qualitative-uv}
\label{sec:app-bop-qualitative}
\begin{figure*}[t]
    \centering
    \includegraphics[width=1.0\linewidth,trim=0 139 0 0,clip]{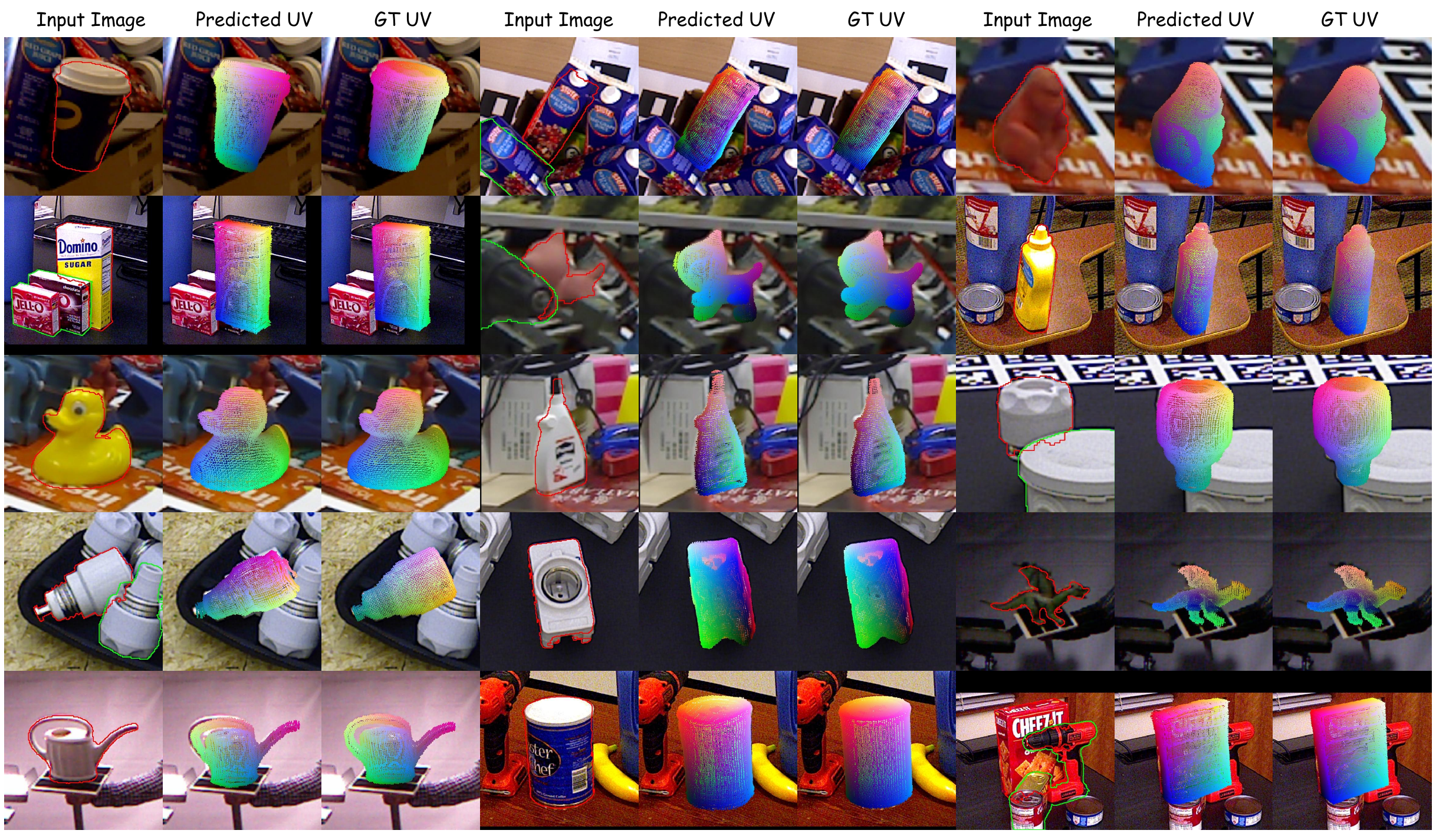}
    \caption{\textbf{Additional BOP real-scene UV field examples.} Each triplet shows the
    input image, predicted UV field, and ground-truth UV field (red contour: visible mask; green contour: occluding objects, where present, drawn for visualization) for one target
    object in a cluttered scene.}
    \label{fig:app-bop-qualitative}
\end{figure*}
\begin{figure*}[t]
    \centering
    \includegraphics[width=\linewidth]{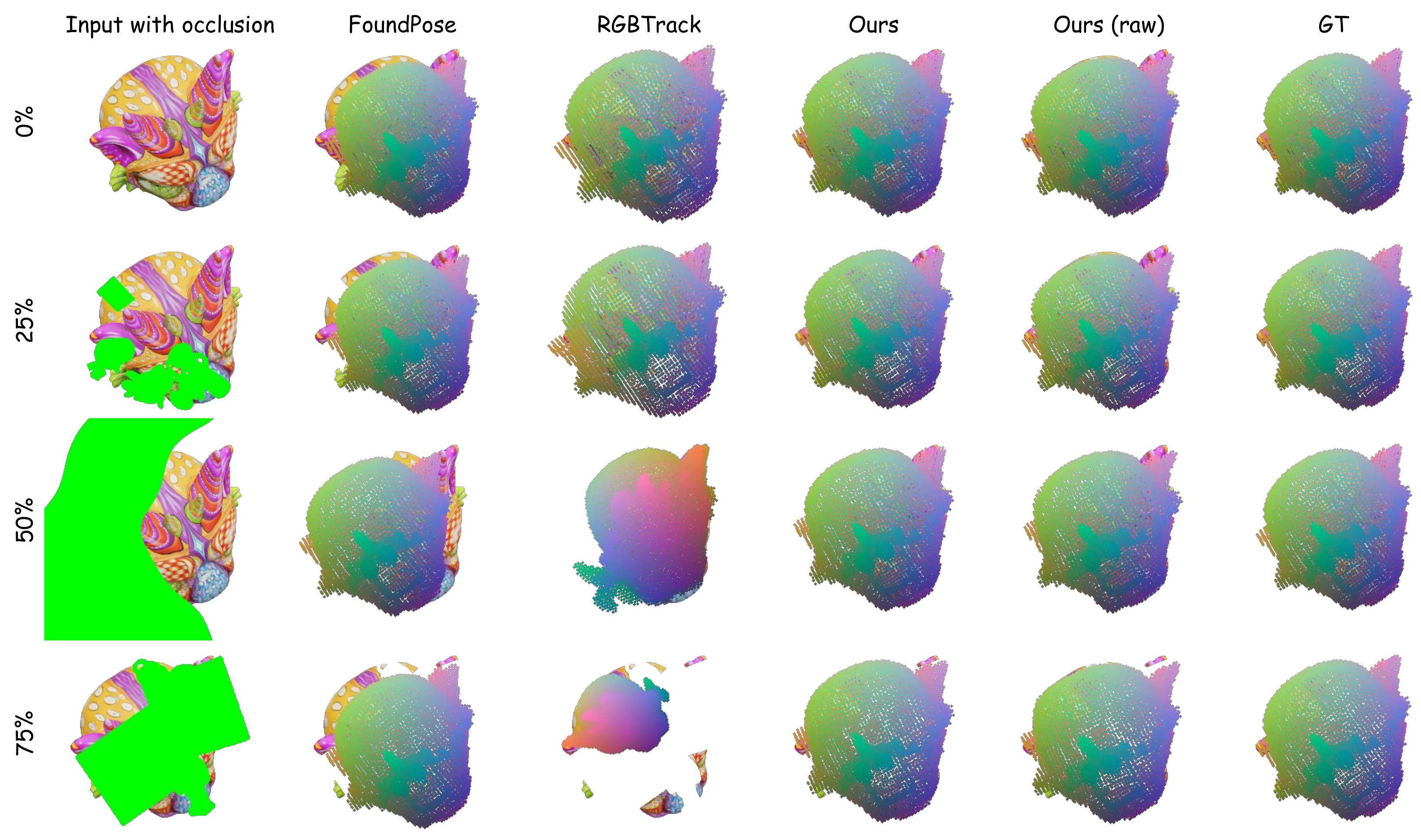}
    \caption{\textbf{All four occlusion levels (0\%, 25\%, 50\%, and 75\%, top to bottom) of one Toys4K example.} Columns show the input crop with occlusion, FoundPose~\cite{ornek2024foundpose}, RGBTrack~\cite{guo2025rgbtrack}, Ours, Ours (raw), and GT from left to right. As in Fig.~\ref{fig:toys4k-qualitative}, each panel draws every occupied voxel at its image position, colored by its 3D normalized object coordinate: FoundPose, RGBTrack, Ours, and GT project the voxels with the respective pose, and Ours (raw) places them at the UV field predicted by our network before PnP.}
    \label{fig:app-toys4k-full}
\end{figure*}

\textbf{BOP scenes.} \Cref{fig:app-bop-qualitative} shows predicted UV fields next to the GT fields on BOP test images. The predicted field covers the whole object, including the parts hidden by other objects (the red contour marks the visible mask of the target and the green contour the occluding objects, where present, drawn for visualization), and its color layout follows the GT field.

\textbf{Toys4K.} \Cref{fig:app-toys4k-full} follows one Toys4K~\cite{stojanov2021using} object through all four occlusion levels, drawn as in Fig.~\ref{fig:toys4k-qualitative}. Without occlusion all methods are close to GT. As the occluder grows, RGBTrack~\cite{guo2025rgbtrack} fails from 50\% occlusion on, while FoundPose~\cite{ornek2024foundpose} keeps the small offset it already has without occlusion; our pose stays close to GT at every level, in line with our results in Tab.~\ref{tab:toys4k-main}. Ours (raw) shows that the predicted field also places the hidden voxels, which have no image evidence.

\begin{figure*}[p]
    \centering
    \includegraphics[width=\linewidth,height=0.93\textheight,keepaspectratio]{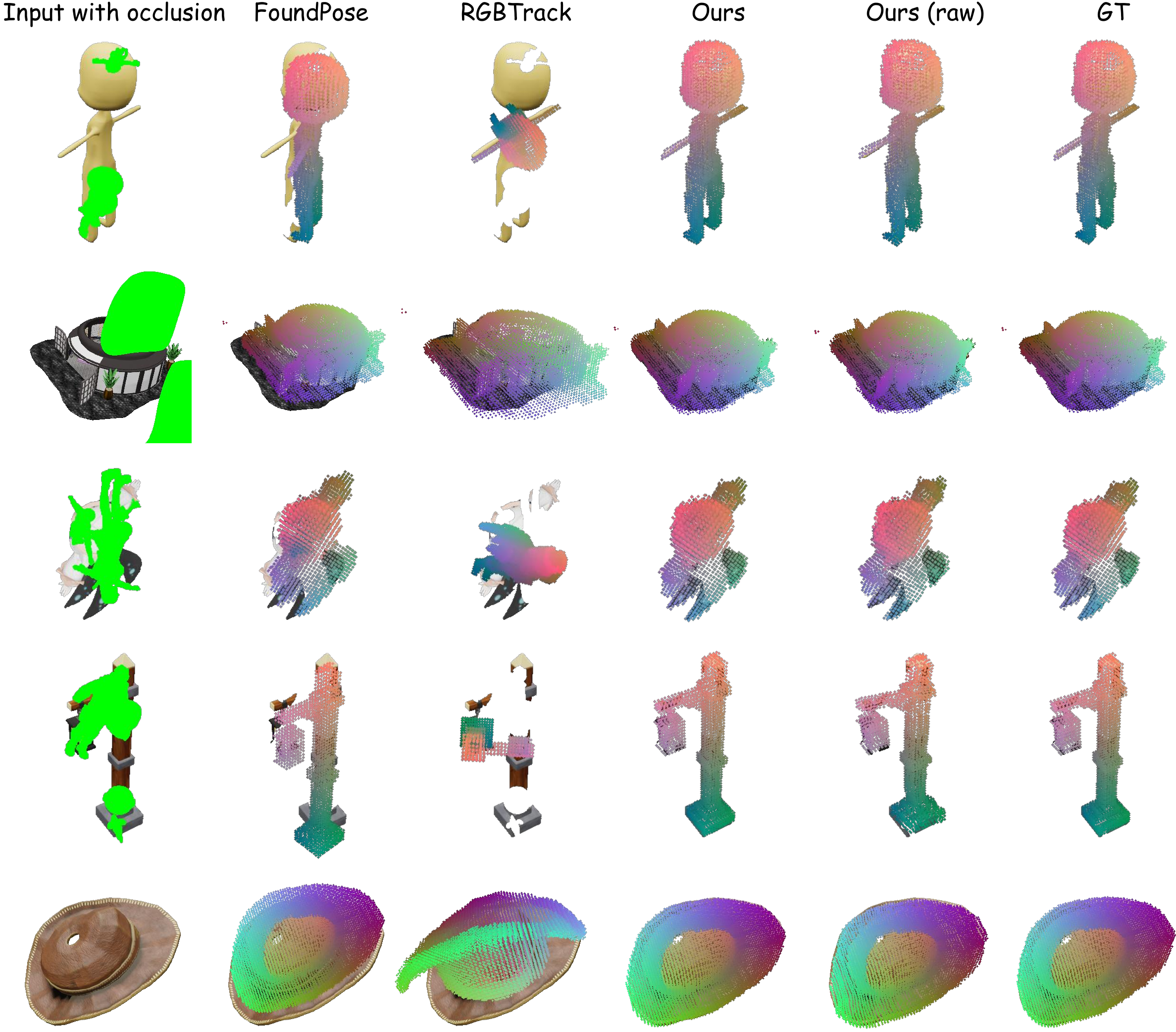}
    \caption{\textbf{Additional qualitative comparisons under Toys4K object-level occlusion.} Each row shows a different target object; columns and visualization are as in \cref{fig:app-toys4k-full}.}
    \label{fig:app-qualitative-uv}
\end{figure*}

\textbf{More Toys4K objects.} \Cref{fig:app-qualitative-uv} shows five further objects at different occlusion levels. The baselines often recover a wrong orientation or position, while our poses agree with GT across object shapes.

\begin{figure*}[p]
    \centering
    \includegraphics[width=\linewidth]{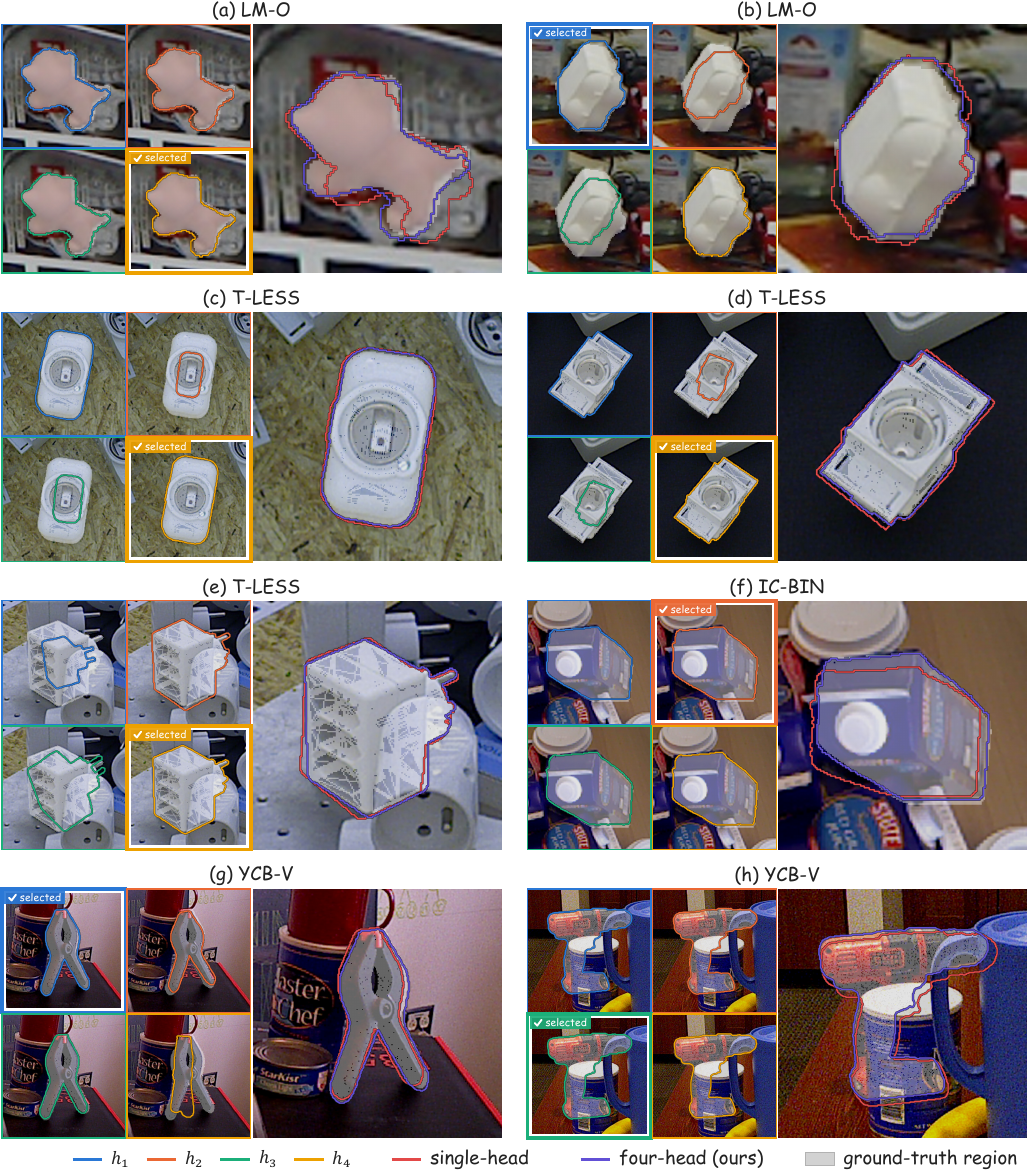}
    \caption{\textbf{More four-head examples on BOP.} Each contour is the outline of the object model rendered with an estimated pose (shaded: GT region). For each example, the grid shows the pose of each head (thick frame, marked \emph{selected}), and the large tile compares the single-head pose with the selected four-head pose.}
    \label{fig:app-bop-four-head}
\end{figure*}

\textbf{Four-head examples.} \Cref{fig:app-bop-four-head} shows eight further BOP examples, drawn as in Fig.~\ref{fig:qualitative}, in which the single-head pose is close but off and the selected four-head pose is accurate (single-head AR 46--75, four-head AR at least 85). In five of them ((b)--(e) and (g)) the heads differ visibly, and the wrong heads are not selected: heads that are too far render too small (\eg, $h_2$ and $h_3$ in (c) and (d)), and $h_4$ in (g) has a wrong rotation. In the other three ((a), (f), and (h)), the heads are close to one another and each already improves on the single-head pose.

\clearpage\twocolumn

\end{document}